\pdfoutput=1
\documentclass[letterpaper, 10 pt, conference]{ieeeconf-modified}

\IEEEoverridecommandlockouts
\usepackage[numbers,sort&compress]{natbib}
\usepackage{graphicx}
\graphicspath{{figures/}}
\usepackage{siunitx}
\usepackage{amsmath}
\usepackage{amssymb}
\usepackage{hyperref}
\usepackage[capitalize]{cleveref}
\usepackage{xcolor}
\usepackage{eso-pic}
\usepackage{tikz}

\DeclareMathOperator{\rank}{rank}
\crefname{equation}{}{}

\title{\LARGE \bf
Bayesian In-Situ Joint-Torque Sensor Calibration for Robotic Hands via Self-Consistency under Contact Constraints
}
\author{Leon Sievers and Berthold Bäuml
\thanks{The authors are with the Learning AI for Dextrous Robots Lab, School of Computation, Information and Technology (CIT), Technical University of Munich, Germany (\href{https://aidx-lab.org/}{\scriptsize\texttt{aidx-lab.org}}), and the DLR Institute of Robotics~\&~Mechatronics (German Aerospace Center). \newline
E-mails: {\scriptsize\texttt{\{leon.sievers, berthold.baeuml\}@tum.de}} \newline
}
}

\newcommand\arxivnotice{%
  \begin{tikzpicture}[remember picture,overlay]
    \node[anchor=north, yshift=-20pt] at (current page.north) {%
      \parbox{\dimexpr\textwidth-\fboxsep-\fboxrule\relax}{%
        \centering\footnotesize\color{gray}%
        This paper has been accepted for publication at the 2026 IEEE-RAS International Conference on Humanoid Robots (Humanoids).%
      }%
    };
    \node[anchor=south, yshift=16pt] at (current page.south) {%
      \fbox{\parbox{\dimexpr\textwidth-\fboxsep-\fboxrule\relax}{%
        \footnotesize\color{gray}%
        \textcopyright~2026 IEEE. Personal use of this material is permitted. Permission from IEEE must be obtained for all other uses, in any current or future media, including reprinting/republishing this material for advertising or promotional purposes, creating new collective works, for resale or redistribution to servers or lists, or reuse of any copyrighted component of this work in other works.%
      }}%
    };
  \end{tikzpicture}%
}

\begin{document}
\AddToShipoutPictureBG*{\arxivnotice}

\newcommand*\Jkinematics{J_{\text{l}}}
\newcommand*\Jc{J_{\text{c}}}
\newcommand*\Jcontact{J_{\text{c}_i}}

\newcommand*\omegam{\mathcal{F}_\text{m}}
\newcommand*\adjointlc{Ad_{\text{lc}}}
\newcommand*\adjointlcT{Ad^{-T}_{\text{lc}}}
\newcommand*\transformlc{T_{\text{lc}}}
\newcommand*\Bc{B_{\text{c}}}
\newcommand*\Bci{B_{\text{c}_i}}
\newcommand*\taui{\tau^{(i)}}
\newcommand*\taumeas{s}
\newcommand*\taumeasi{\taumeas^{(i)}}

\newcommand*\Lambdatau{\Sigma_{\tau}}
\newcommand*\Lambdataum{\Sigma_{s}}
\newcommand*\Identity{I}

\newcommand*\ourtheta{\Theta}
\newcommand*\optimaltheta{\ourtheta^*}
\newcommand*\Deltatau{\Delta s}
\newcommand*\Deltataucov{\hat{s}}

\newcommand*\invmeasfun{h_{s}(\tau^{(i)}, \ourtheta)}
\newcommand*\measurementfunmodel{h_{s}(\tau, \ourtheta)}

\newcommand*\Ji{J_{h_s}^{(i)}}

\newcommand*\LambdaTheta{\Sigma_{\Theta}}

\newcommand*\legittorquespace{\mathcal{E}}
\newcommand*\legittorquespacei{\mathcal{E}^{(i)}}

\newcommand*\wrenchregular{\mathcal{F}}

\maketitle
\pagestyle{empty}

\begin{abstract}
Dexterous manipulation with multi-fingered robotic hands depends on the precise control of contact forces. For torque-controlled hands, achieving the necessary reliability and — especially for learning in simulation — successful sim-to-real transfer relies heavily on accurately calibrated torque sensing.
Conventional calibration methodologies, however, are notoriously tedious, often demanding specialized external measurement hardware and partial system disassembly.
This paper introduces a novel, autonomous approach that calibrates a complete multi-fingered hand in situ within minutes, simply through pairwise fingertip contacts in multiple configurations.
Adding a single external reference measurement then even allows correct metric scaling.\\
The proposed framework exploits the fact that a low-dimensional contact wrench induces a self-consistency constraint on the joint torques of the involved fingers, completely bypassing the need to know the wrench's actual value.
Building on this, we present a thorough Bayesian formulation that accounts for sensor and contact-model uncertainty, integrates optional external measurements, and conduct a comprehensive observability analysis.
In experiments with the DLR Hand II, our automated procedure achieves a precision on par with the manual benchmark (which requires disassembling the hand) resulting in a force error of only \SI{0.39}{N} at the fingertip.

Website: \href{https://aidx-lab.org/2026-humanoids-contact/}{\scriptsize\texttt{https://aidx-lab.org/2026-humanoids-contact/}}
\end{abstract}

\section{Introduction}
\label{sec:intro}
\begin{figure}[t!]
  \centering
  \begin{minipage}{0.49\linewidth}
    \centering
    \includegraphics[width=\linewidth]{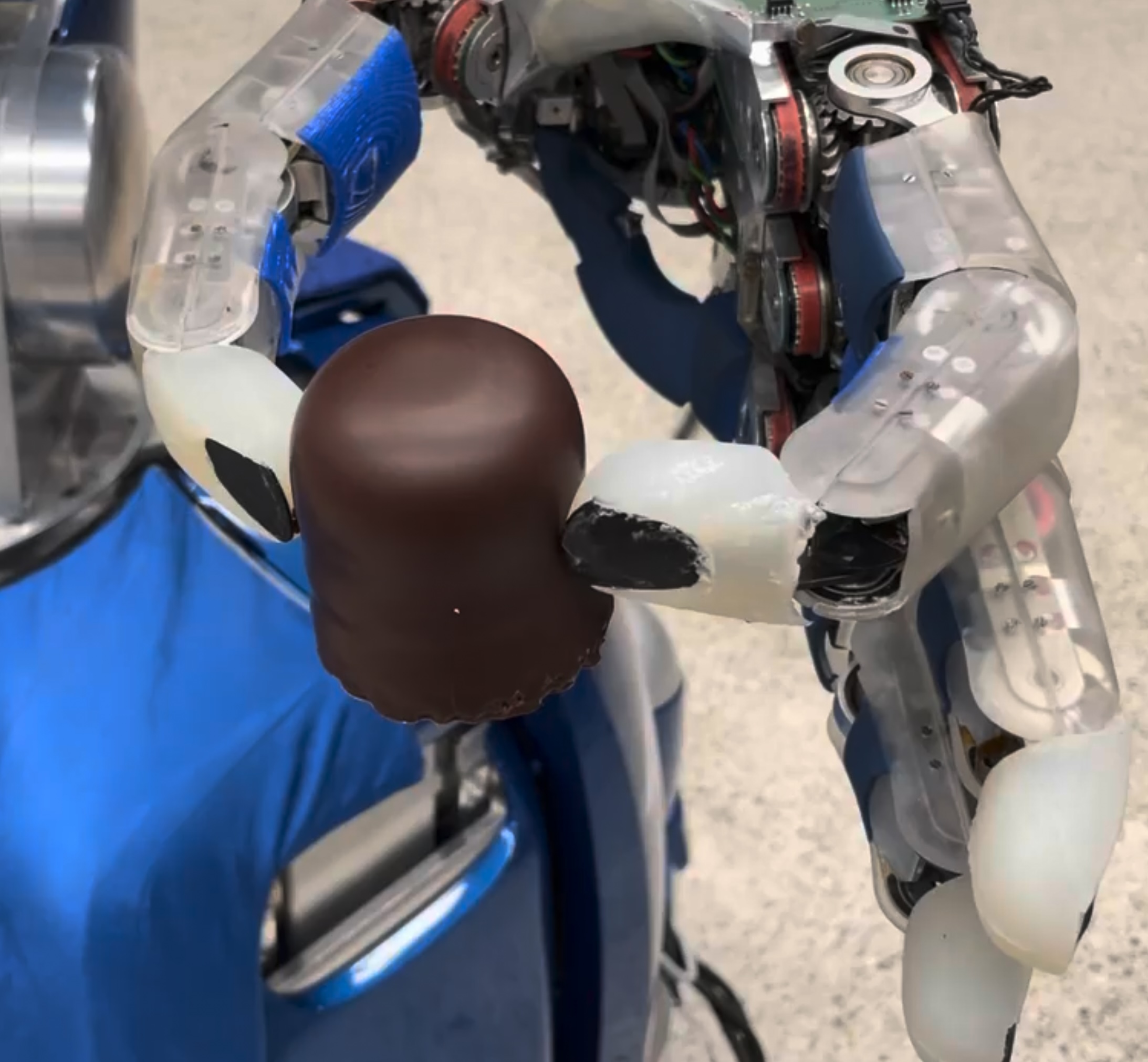}
  \end{minipage}\hfill
  \begin{minipage}{0.49\linewidth}
    \centering
    \includegraphics[width=\linewidth]{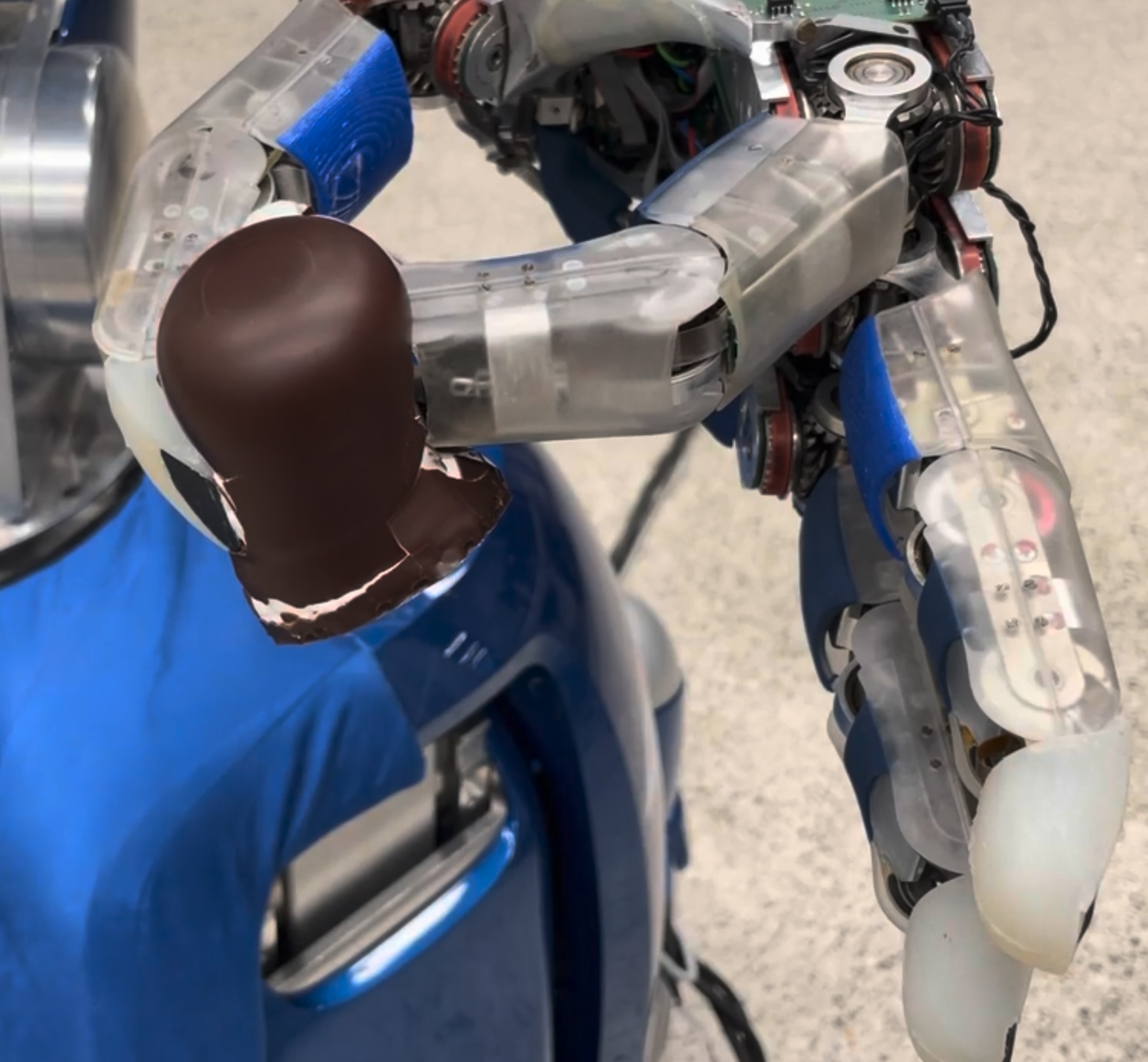}
  \end{minipage}
  \caption{Example of the importance of precise control of contact forces in handling delicate objects. The DLR Hand~II is holding a chocolate marshmallow between its fingers.
  \emph{Left:} With the correct grasp force, the marshmallow is held securely.
  \emph{Right:} Increasing the force by only \SI{0.5}{N} crushes it, while reducing it by only \SI{0.5}{N} already causes the marshmallow to drop (see also the accompanying video).}
  \label{fig:marshmallow_grasp}
\end{figure}

Dexterous manipulation with robotic hands depends on sensitive skin or well-calibrated joint-torque sensors to robustly handle the complex contact situations, especially in grasping or in-hand manipulation of objects \cite{Sievers2022}, \cite{Roestel25}.
\cref{fig:marshmallow_grasp} shows an example that even small sensor errors can lead to destructive behavior or the inability to maintain a stable grasp when handling delicate objects like a marshmallow.
For hands equipped with joint-torque sensors, maintaining this precision requires in-situ calibration procedures for the fully assembled hand, as sensor drift and mechanical wear necessitate frequent recalibration.
While a wide range of established measurement setups exists for standard robotic arms, multi-fingered hands often demand notoriously tedious procedures:
Conventional methodologies often require partial or complete system disassembly to calibrate each joint individually, paired with expensive external measurement equipment.

To bridge this gap, this work introduces a novel, highly autonomous method for the in-situ calibration of dexterous hands.
By utilizing contact constraints and the kinematic structure resulting in self-consistency constraints on the torques, the proposed framework eliminates the need for hardware teardowns.
\begin{figure}
  \centering
  \includegraphics[width=0.5\linewidth]{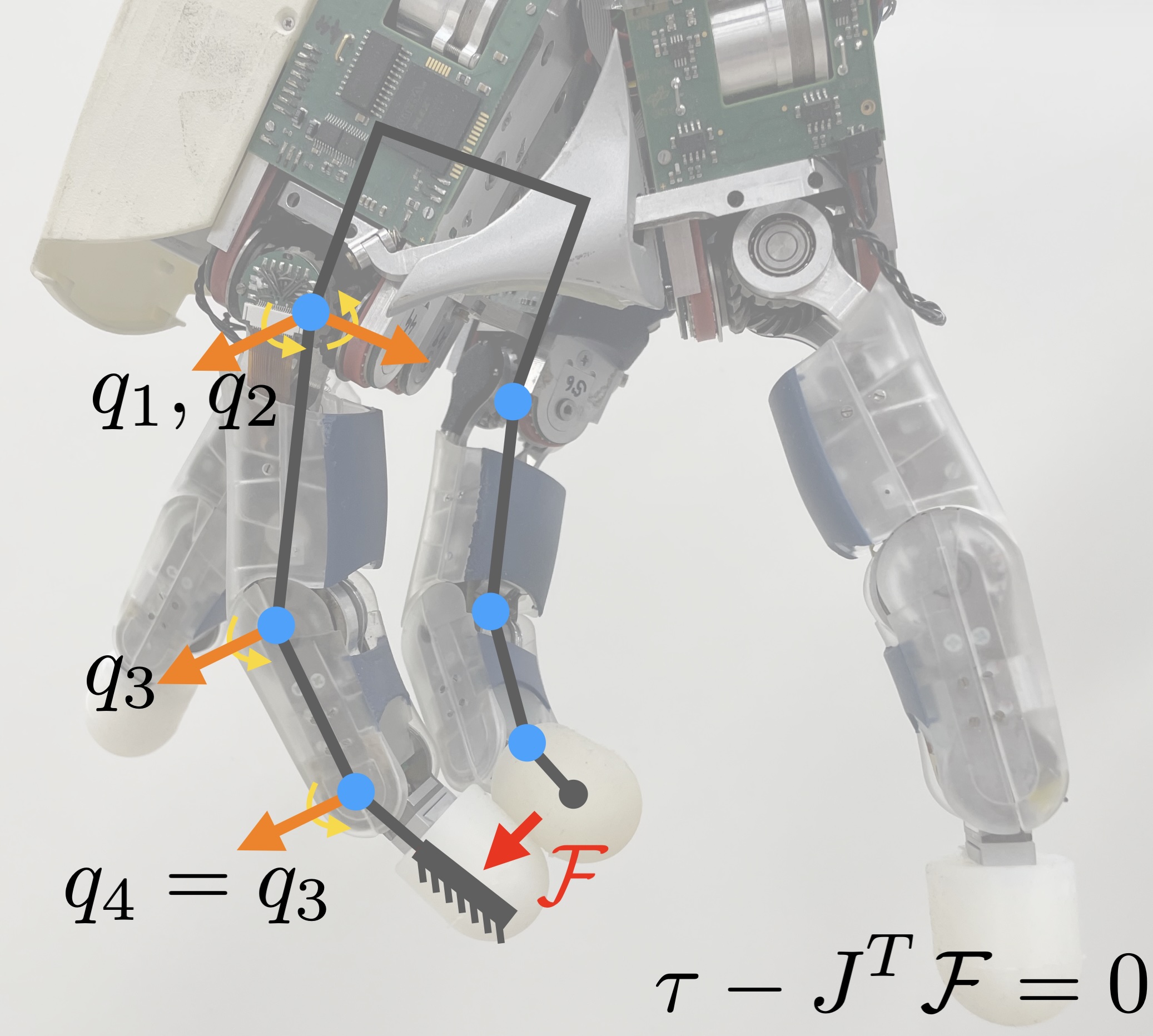}
  \caption{
  The structure as explained in \cref{fig:structure} is highlighted at the \hbox{DLR Hand~II}.
  Two fingers attached to the same base are in contact.
  While the joint torque is measurable in all six joints, the wrench exerted at the contact point can only be four-dimensional, since the soft-finger contact between the fingertips transmits only three forces and a torque around the contact normal.
  Therefore, the resulting joint torques are confined to a four-dimensional subspace, directly defined by $\tau = J^T \mathcal{F}$ and the contact model.
  }
  \label{fig:hand2}
\end{figure}
\begin{figure}
    \centering
    \includegraphics[width=0.9\linewidth]{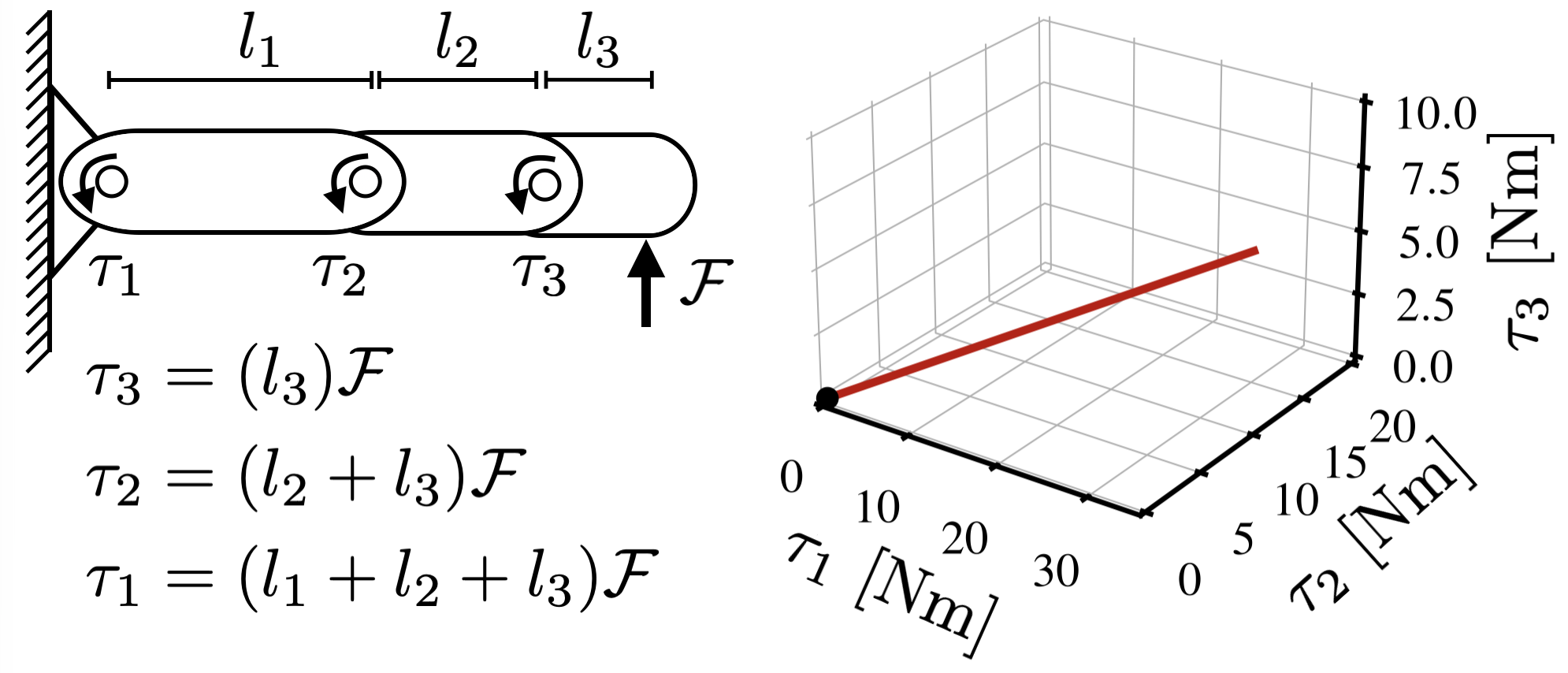}
    \caption{A robotic finger with three DOF and an applied wrench $\mathcal{F}$ (e.g., by pressing against a surface).
    The three serial links possess lengths $l_1$ through $l_3$.
    The unknown external wrench $\mathcal{F}$ is assumed to be one-dimensional and applied to the fingertip.
    Consequently, the resulting three-dimensional joint torques, $\tau_1$ through $\tau_3$, are constrained to a one-dimensional linear manifold.
    The singular configuration is chosen solely for clarity of illustration and implies no loss of generality.
    The statement holds equally for arbitrarily complex kinematics and joint configurations, as shown in \cref{fig:structure}.}
    \label{fig:subspace}
\end{figure}
\subsection{Related Work}
\citet{Kim2013} calibrate the torque sensors of an assembled finger by recording data using an external load cell, requiring a tedious disassembly and reassembly procedure as well as expensive external equipment.
\citet{Briot2014} drive the robot dynamically along trajectories to calibrate parameters, including torque sensing, using an additional calibrated weight.
Identifying a full inverse dynamics model requires joint calibration of all dynamic parameters. This approach is mathematically ill-conditioned for highly over-motored, low-inertia systems (such as robotic fingers), because the negligible inertial terms cause the plant to behave practically as a first-order system.
\citet{Lee2007} and \citet{Traversaro15} utilize external weights manually attached to the system to record measurements under well-defined conditions.

While the calibration method presented by \citet{Chavez19} requires no external equipment, the approach relies on a well-known mass model.
Moreover, calibration data can only be acquired from a limited subset of possible measurements, as no additional loads are applied.
Although \citet{Shin25} eliminate the need for specialized measurement hardware, their approach only calibrates an external 6-DOF wrench sensor in combination with the robot base, and the applied loads are strictly limited to the static weight of the mounted gripper, while additional external plates are still required.
\citet{Lim23} present an approach to estimate external torques using a neural network without any explicit torque sensors.
To train the estimator, additional built-in wrench sensors are used.
\citet{Briot2014_base} use information arising from closed-loop kinematics, but the calibration is conducted on data from dynamic movements.
\citet{Bennett90} gather information about hand kinematics by constraining fingertip positions relative to each other, but no information about torques or dynamics is obtained.
In their work, \citet{Lange21} propose a real-time torque observer for a tendon-driven hand.
However, because the estimation must be frozen upon detecting external contact, online calibration only occurs before and after object manipulation, excluding the most critical operating range.
While \citet{Tenhumberg2023-Hand} use recorded contact situations between two fingertips directly without additional equipment, they again calibrate only the kinematics.
In this work, we show that the torque sensors can also be calibrated via pairwise contacts only.
In contrast to existing force/torque sensor calibration or estimation approaches \cite{Kim2013}--\cite{Briot2014_base}, neither external loads or sensors nor a mass or inertial model is required, apart from an optional single measurement for metric scaling.
Instead, the information arises from the unknown contact wrench spanning a lower-dimensional space than the joint torques.
Consequently, the force range covered during calibration is not limited by the available reference weights but can be chosen freely to match the intended operating range of the hand.
In contrast to \cite{Lange21}, data is acquired precisely in contact.
The self-contact approaches \cite{Bennett90}, \cite{Tenhumberg2023-Hand} exploit contact as a geometric constraint to calibrate the kinematics, whereas here it serves as a constraint that makes torque sensor parameters observable.

\subsection{Contributions}
This work presents a novel probabilistic framework for calibrating the joint torque sensors of robotic hands, requiring only a single external measurement when metric scaling is desired.
To the best of the authors' knowledge, this work establishes the first highly autonomous, in-situ torque-sensor calibration methodology applicable to complete robotic hand systems.
The specific contributions of this paper are threefold.
First, a self-consistent probabilistic calibration methodology that leverages inherent structural constraints is introduced.
By projecting Cartesian wrench covectors into the joint-torque covector space using the transposed kinematic Jacobian, vital calibration data is extracted without requiring a priori knowledge of the wrench or a load model.
Second, the proposed framework enables in-situ execution, without requiring external hardware.
The approach entirely eliminates the need for tedious system disassembly or specialized measurement hardware.
Finally, experimental validation on the DLR Hand~II demonstrates high calibration accuracy.
The automated procedure, completed in approximately six minutes, reduces the torque-sensor error to an average equivalent force error of $\SI{0.39}{N}$ at the fingertip, which is quantitatively on par with the highly meticulous manual calibration.
\begin{figure}
    \centering
    \includegraphics[width=0.8\linewidth]{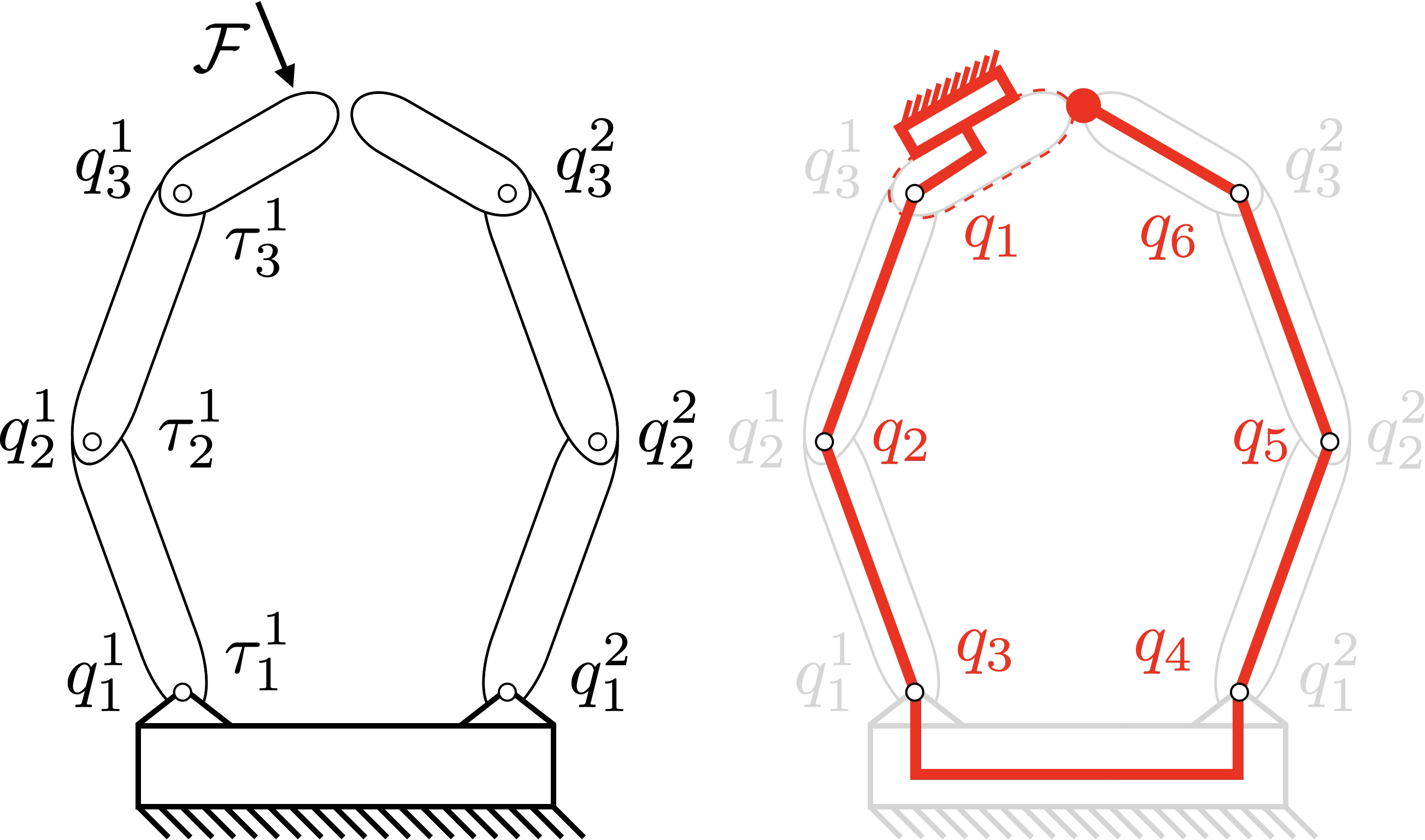}
    \caption{\textit{Left}: The kinematics of a robotic hand (black/grey).
    A wrench $\mathcal{F}$ acts on the last link of finger $1$ inducing torques $\tau^1_k$ at the joints.
    \\ \textit{Right}: Both fingers, each with three joints $q_1$, $q_2$, and $q_3$, touch each other's last link, resulting in a closed kinematic chain.
    The chain can be opened virtually between the last links of the two fingers, resulting in a kinematic structure with seven links including the hand base and six DOF (red).}
    \label{fig:structure}
\end{figure}

\section{Torque Calibration via Self-Consistency}
\label{sec:calibration}
The goal is to calibrate the joint-torque sensors in situ, i.e., without any disassembly, automatically within only a few minutes.
A kinematic tree structure with a known model and calibrated position sensing is assumed, the latter of which can be obtained using the automatic method proposed by \citet{Tenhumberg2023-Hand}.
\subsection{Contact Wrench Constrains Torque Manifold}
Consider a robotic kinematic chain of two fingers in contact with an $n$-dimensional joint configuration $q \in \mathbb{R}^n$ subject to the contact wrench $\mathcal{F}$ applied at the contact point as shown in \cref{fig:structure}.
Our methodology leverages the well-known mapping induced by the transposed kinematic Jacobian $J^T$, namely
\begin{equation}
\tau = J^T \mathcal{F},
\end{equation}
to formulate a novel probabilistic framework.
Projecting Cartesian wrench covectors into the $\mathbb{R}^n$ joint-torque covector space $\left(\wrenchregular \mapsto \tau\right)$ allows the extraction of information for the calibration directly from contact states.
This works for systems in which the number of joints $n > \dim_{\text{e}}\mathcal{F}$, where $\dim_{\text{e}}\mathcal{F}$ is the effective dimension of the contact wrench when certain wrench dimensions are not feasible because of the assumed friction model or the measurement setup.
\cref{fig:subspace} shows an example of how a one-dimensional contact force determines the torque for the whole three-dimensional chain.

The actual wrench that can occur due to a contact between two fingertips depends on the assumed friction model (or applied mounting), and therefore on the contact selection matrix $\Bc$ for each contact \cite{murray1994}.
A contact selection matrix is a $6 \times 6$ diagonal matrix with a $1$ or a $0$ entry on the main diagonal (when expressed in the contact frame) indicating whether a force or a torque can actually act along or around this axis.
Frictionless point contacts allow only a single dimension, i.e. $\rank(\Bc)=1$, while e.g. completely fixed fingertips can support a six-dimensional wrench leading to the identity matrix $\Bc = \Identity_6$.
How to select $\Bc$ adequately is discussed in \cref{sec:contact_mismatch}.
While integrating a more precise friction model or constraining the viable directions and ratios of wrench components could enrich the information yielded by each measurement, the fundamental strength of this methodology lies in its minimal reliance on a priori assumptions, thereby providing exceptional robustness and broad applicability.
The contact matrix is chosen appropriately if it yields the minimal $\rank(\Bc)$ while satisfying $\Bc \mathcal{F} = \mathcal{F}$ for all $\mathcal{F}$ that can occur in real contact situations or mountings.
\cref{fig:hand2} shows a typical contact scenario: The two fingers are in contact, with a four-dimensional wrench acting between the fingertips.
This wrench can always be transformed into a torque $\tau$ in the joint covector space using
\begin{equation}
    \begin{aligned}
        \tau &= \Jkinematics^T(q)\adjointlcT \Bc \mathcal{F}\\
        &=\Jc^T \mathcal{F},
    \end{aligned}
\end{equation}
with
\begin{equation*}
    \Jc^T = \Jkinematics^T(q)\adjointlcT \Bc.
\end{equation*}
$J_\text{l}(q) \in \mathbb{R}^{6 \times n}$ denotes the Geometric Jacobian describing the spatial velocity of a frame $\{l\}$, fixed in the contacting link, relative to the kinematic base frame $\{b\}$.
This Jacobian is expressed in the link coordinate system $\{l\}$ and is assumed known from prior kinematic calibration.
$\adjointlc$ is the adjoint representation of the transformation $\transformlc$ from the contact point coordinate system $\{c\}$ into the link coordinate system $\{l\}$.
Consequently, $\adjointlcT$ represents the coadjoint transformation for the wrenches from the contact- into the link coordinate system.

The contact point coordinate system \{c\} must be chosen such that the $z$ axis points into the object along the contact normal, which keeps friction models interpretable.

It is clear that the true torque $\tau$ induced by any wrench $\mathcal{F}$ in the static setting is strictly confined to the column space of $\Jc^T$, $\operatorname{Col}(\Jc^T)$, denoted by $\legittorquespace$, with $\legittorquespace \subseteq \mathbb{R}^n$ and shaped by the contact model defining the possible static wrenches as well as the kinematics that form the tangent space.
Assuming the system is in steady state and the measurement is either gravity compensated or the system's mass is negligible, this is the only applied torque.
In settings where $n > \rank(\Jc^T)$ because of the number of joints, kinematic singularities, or the selected contact model, it can be stated that $\legittorquespace \subsetneq \mathbb{R}^n$, meaning the feasible torques are constrained to a linear subspace of the cotangent space at the given configuration.
This enables the probabilistic formulation presented in the next subsection.

\subsection{Bayesian Formulation}
When collecting calibration data, it is assumed that only a single external wrench is applied at a time and that the system is in steady state ($\dot{q} = \boldsymbol{0},\ \ddot{q} = \boldsymbol{0}$), such that no torques are induced by gravitational, inertial or centripetal effects.
With $N$ recorded data samples in the dataset $D = \{(q^{(i)}, \taumeasi)\}_{i \in [\![1,N]\!]}$ containing the measured joint torque $\taumeasi \in \mathbb{R}^n$, a probabilistic model can be formulated as shown in \cref{fig:graph}.
To formulate the overall calibration problem, individual measurements are denoted by adding an index to these variables.
While the true torque $\taui$ induced by an external wrench is rigorously defined as a covector within $\legittorquespacei$, the physical torque sensors map these torques bijectively into measurements in $\mathbb{R}^n$.
Consequently, the measurement noise, which arises from sensor electronics rather than the kinematic manifold, is properly modeled in Euclidean space, where the sensor covariance naturally provides the metric for a statistical formulation:
\begin{figure}
    \centering
    \includegraphics[width=0.5\linewidth]{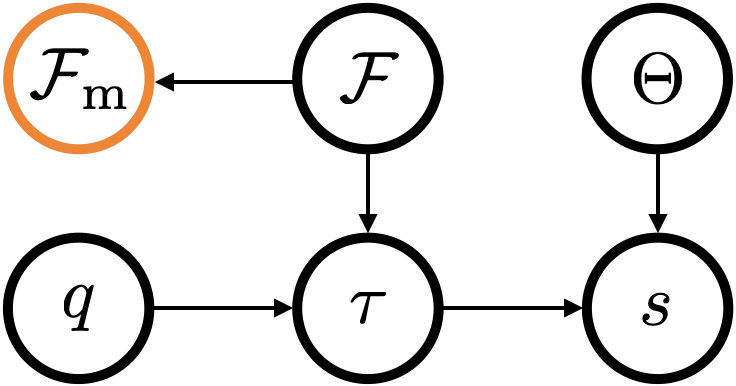}
    \caption{Probabilistic graphical model of the torque calibration framework.
    Any wrench $\mathcal{F}$ can act on a point in the kinematic chain, inducing the actual torque $\tau$.
    Due to systematic sensor errors, modeled by parameters $\ourtheta$, and noise, the measured torque $\taumeas$ deviates.
    The final calibration parameters $\Theta$ are optimized using the posterior distribution \cref{eq:posterior}.
    In case a wrench is also measured externally, the measurement $\omegam$ becomes available.
    The joint angles $q$ in the graph are precisely known, so no uncertainty is propagated.
    }
    \label{fig:graph}
\end{figure}
it is assumed that each torque measurement is drawn from a normal distribution
\begin{equation*}
    p(\taumeasi \mid \tau^{(i)}, \ourtheta) = \mathcal{N}(\taumeasi;\, \invmeasfun, \Lambdataum)
\end{equation*}
with $\invmeasfun$ denoting the sensor model, which maps the true torque $\taui$ to the expected measurement and is parameterized by the calibration parameters $\ourtheta$.
The model is chosen as an affine function with one gain and one offset per joint, $\invmeasfun = \operatorname{Diag}(g)\,\taui + o$, where $\ourtheta = [g^T, o^T]^T$ with gains $g \in \mathbb{R}^n$ and offsets $o \in \mathbb{R}^n$.
$\Lambdataum$ denotes the covariance matrix of the Gaussian measurement noise, which can be chosen to capture arbitrary Gaussian correlation if a sensor noise model is known, or as $\Lambdataum = \operatorname{Diag}(\sigma_{s}^2)$, to assume uncorrelated sensor noise.
The goal is to estimate the unknown model parameters $\ourtheta$ from observational data.
For each sample, the acting wrench $\mathcal{F}^{(i)}$ may additionally be measured by an external sensor, yielding $\mathcal{F}_\text{m}^{(i)} \sim \mathcal{N}(\mathcal{F}^{(i)}, \Sigma_{\mathcal{F}_\text{m}}^{(i)})$.
Assuming an uninformative prior on $\mathcal{F}^{(i)}$, this gives $p(\mathcal{F}^{(i)} \mid \mathcal{F}_\text{m}^{(i)}) = \mathcal{N}(\mathcal{F}^{(i)};\, \mathcal{F}_\text{m}^{(i)}, \Sigma_{\mathcal{F}_\text{m}}^{(i)})$.
If no external measurement is available, the wrench is treated as unknown, as analyzed in \cref{sec:unknown_loads}.
The torque induced by the wrench, $p(\taui \mid \mathcal{F}^{(i)}) = \mathcal{N}(\taui;\, \Jcontact^T\mathcal{F}^{(i)}, \Lambdatau)$, may carry uncertainty $\Lambdatau$ from imperfect kinematics.
The likelihood of the measured torques conditioned on $\ourtheta$ and the measured wrench $\mathcal{F}_\text{m}^{(i)}$ can be expressed as
\begin{equation}
    \label{eq:integralized}
    \begin{split}
        &p(\taumeasi \mid \ourtheta, \mathcal{F}_\text{m}^{(i)} ) \\
        &= \iint p(\taumeasi \mid \taui, \ourtheta) \, p(\taui \mid \mathcal{F}^{(i)}) \\
        &\hphantom{{}= \iint}\, p(\mathcal{F}^{(i)} \mid \mathcal{F}_\text{m}^{(i)}) \,d\mathcal{F}^{(i)} \,d\tau^{(i)}\\
        &= \iint \mathcal{N}(\taumeasi;\, \invmeasfun, \Lambdataum) \\
        &\hphantom{{}= \iint}\, \mathcal{N}(\taui;\, \Jcontact^T \mathcal{F}^{(i)}, \Sigma_\tau)\\
        &\hphantom{{}= \iint}\, \mathcal{N}(\mathcal{F}^{(i)};\, \mathcal{F}_\text{m}^{(i)}, \Sigma_{\mathcal{F}_{\text{m}}}^{(i)}) \,d\mathcal{F}^{(i)} \,d\tau^{(i)}.
    \end{split}
\end{equation}
When assuming Gaussian distributions for all three terms and $\invmeasfun$ being an affine function consisting of an offset and a gain, the resulting Gaussian distribution following from \cref{eq:integralized} is
\begin{equation}
        p(\taumeasi \mid \ourtheta, \mathcal{F}_\text{m}^{(i)}) = \mathcal{N} \big( \taumeasi;\, h_{s}(\Jcontact^T\mathcal{F}_\text{m}^{(i)}, \Theta), \Sigma_{\Deltataucov}^{(i)} \big)
    \label{eq:likelihood}
\end{equation}
with
\begin{equation}
    \label{eq:Deltataucov}
    \Sigma_{\Deltataucov}^{(i)} = \Ji(\Jcontact^T\Sigma_{\mathcal{F}_{\text{m}}}^{(i)}\Jcontact+\Lambdatau) \Ji{^T} + \Lambdataum
\end{equation}
linearly transforming the covariance matrix using the Jacobian of the measurement function evaluated at $\taui$, denoted as $\Ji = \frac{\partial \measurementfunmodel}{\partial \tau} \bigg\rvert_{\tau=\taui}$.
Since $\measurementfunmodel$ is affine in $\taui$, its Jacobian depends solely on the gain parameters in $\Theta$ and does not require the value of $\taui$.
For the sake of notational clarity, the explicit dependence of $\Ji$ and consequently $\Sigma_{\Deltataucov}^{(i)}$ on $\Theta$ is omitted in the notation for readability.
In addition, a Gaussian prior
\begin{equation}
    \label{eq:disttheta}
    p(\ourtheta) = \mathcal{N}(\ourtheta;\, \Theta_0, \LambdaTheta)
\end{equation}
for the parameters $\Theta$ is introduced, with $\Theta_0$ denoting the nominal parameters and the diagonal covariance matrix $\LambdaTheta$ representing the uncertainty of these parameters.
Applying Bayes' rule yields the unnormalized posterior distribution of $\Theta$ by combining the prior \cref{eq:disttheta} with the likelihood \cref{eq:likelihood}:
\begin{equation}
    \label{eq:posterior}
    \begin{split}
        p(\ourtheta \mid \taumeas, \omegam) &\propto p(\ourtheta) \prod_{i=1}^{N} p(\taumeasi \mid \ourtheta, \mathcal{F}_\text{m}^{(i)}).
    \end{split}
\end{equation}
\subsection{Inference Procedure}
The goal of a calibration process is finding the maximum a posteriori (MAP) over the parameters $\ourtheta$ with $\optimaltheta$ denoting the optimal set.
\subsubsection{External Measurements}
The MAP estimate is obtained by minimizing the negative log-posterior
\begin{equation}
    \label{eq:map_optimization}
    \begin{split}
        \optimaltheta = \operatorname*{arg\,min}_{\ourtheta} \Bigl[ &\frac{1}{2} (\ourtheta - \Theta_0)^T \LambdaTheta^{-1} (\ourtheta - \Theta_0) \\
        &+ \frac{1}{2} \sum_{i=1}^{N} \Bigl( \big(\Deltatau^{(i)}(\ourtheta)\big)^T \, \bigl(\Sigma_{\Deltataucov}^{(i)}\bigr)^{-1} \, \Deltatau^{(i)}(\ourtheta) \\
        &\hphantom{+ \frac{1}{2} \sum_{i=1}^{N} \Bigl(} - \log \det \bigl(\Sigma_{\Deltataucov}^{(i)}\bigr)^{-1} \Bigr) \Bigr]
    \end{split}
\end{equation}
with the error
\begin{equation}
    \Deltatau^{(i)}(\ourtheta) = \taumeasi - h_{s}(\Jcontact^T\mathcal{F}_\text{m}^{(i)},\Theta ).
\end{equation}

The covariance matrix of the measurement likelihood $\Sigma_{\Deltataucov}^{(i)}$, is dependent on Gaussian measurement noise parameterized by $\Lambdataum$.
Furthermore, assuming exact kinematics without associated sensor noise, the nominal torques covariance vanishes, yielding \mbox{$\Lambdatau = \mathbf{0}$}.
In this setup, an externally measured wrench is exerted upon the tip of the robotic finger, as illustrated in the left subplot of \cref{fig:structure}.
The uncertainty $\Sigma_{\mathcal{F}_\text{m}}^{(i)}$ of the wrench measurement is then transformed and added to the joint torque measurement's total covariance \cref{eq:Deltataucov}.
Sampling a sufficient number of contact wrenches in combination with the torque sensor readings contains sufficient information to calibrate the model parameters $\ourtheta$ by solving \cref{eq:map_optimization}.

\subsubsection{Information Gain Without Known Loads}
\label{sec:unknown_loads}
Analyzing this probabilistic formulation reveals a counterintuitive but highly advantageous property: operating with an unknown external wrench, equivalent to a sensor uncertainty approaching infinity, does not result in a total loss of calibration information.
As already established in \cref{sec:calibration}, any external wrench only induces torques within the subspace $\mathcal{E} = \operatorname{Col}(\Jcontact^T)$.
Whenever $n > \rank(\Jcontact^T)$, a non-trivial complement remains, namely the left null space of $\Jcontact^T$, which no wrench can reach.
This holds even as the uncertainty of the applied wrench grows without bound.
Setting $\Lambdatau = \mathbf{0}$ again, defining $A^{(i)}=\Ji\Jcontact^T$ and parameterizing $\Sigma_{\mathcal{F}_{\text{m}}}^{(i)} = \sigma_{\mathcal{F}_{\text{m}}}^2 I$, the Woodbury matrix identity yields the limit of the total precision matrix:
\begin{equation}
    \begin{split}
        &\lim_{\sigma_{\mathcal{F}_{\text{m}}} \to \infty} \bigl(\Sigma_{\Deltataucov}^{(i)}\bigr)^{-1} \\
        &\quad = \lim_{\sigma_{\mathcal{F}_{\text{m}}} \to \infty}
            \bigl( A^{(i)} \Sigma_{\mathcal{F}_{\text{m}}}^{(i)} A^{(i)T} + \Lambdataum \bigr)^{-1} \\
        &\quad = \lim_{\sigma_{\mathcal{F}_{\text{m}}} \to \infty}
            \Bigl[ \Lambdataum^{-1} - \Lambdataum^{-1} A^{(i)} \\
        &\qquad\qquad \bigl( (\Sigma_{\mathcal{F}_{\text{m}}}^{(i)})^{-1} + A^{(i)T} \Lambdataum^{-1} A^{(i)} \bigr)^{-1}
            A^{(i)T} \Lambdataum^{-1} \Bigr] \\
        &\quad = \Lambdataum^{-1} - \Lambdataum^{-1} A^{(i)}
            \bigl( A^{(i)T} \Lambdataum^{-1} A^{(i)} \bigr)^{\dagger} A^{(i)T} \Lambdataum^{-1} \\
        &\quad = \Lambdataum^{-1} \bigl( I - P^{(i)} \bigr)
    \end{split}
\end{equation}
with
$$
P^{(i)} = A^{(i)}(A^{(i)T} \Lambdataum^{-1} A^{(i)})^{\dagger}A^{(i)T} \Lambdataum^{-1}.
$$
Here, $P^{(i)}$ is a projector onto $\Ji\mathcal{E}$ satisfying
$$
\Lambdataum^{-1}(I - P^{(i)}) = (I - P^{(i)})^T \Lambdataum^{-1}(I - P^{(i)}),
$$
which directly projects the residual $\Deltatau^{(i)}$ (see \cref{eq:map_optimization}) onto the subspace orthogonal to any feasible torque induced by a wrench.
For intuition, consider \cref{fig:subspace} where $\Ji\mathcal{E}$ reduces to the red line: any residual along it could stem from some unknown wrench and is removed by $I-P^{(i)}$, whereas a component pointing away from it cannot be produced by any contact wrench and thus reveals calibration errors.
In this limit the value of the measured wrench $\mathcal{F}_\text{m}^{(i)}$ no longer affects the cost at all, since every residual change it induces lies within $\Ji\mathcal{E}$; it may thus be chosen arbitrarily, e.g. $\mathcal{F}_\text{m}^{(i)} = \mathbf{0}$, so only the measured torques $\taumeasi$ are required for the calibration.
Just a common scaling of all gains remains unobservable in this setting, since it is indistinguishable from an equally scaled unknown wrench.
The offsets, in contrast, do not cancel and are fully observable as shown in the next section.
This property enables the use of samples even when the acting wrench is unknown, like two fingers pressing against each other.

Besides the quadratic terms, the objective in \cref{eq:map_optimization} contains the log-determinant of the total precision matrix, which diverges in this limit.
By omitting the uninformative dimensions, the true probability density on the active subspace is exactly normalized by the pseudo-determinant.
For isotropic sensor noise, $\Lambdataum = \sigma_{s}^2 I$, the non-zero eigenvalues all equal $\sigma_{s}^{-2}$, regardless of how the gains in $\Theta$ orient $\Ji\mathcal{E}$.
The term is then constant and can be omitted, whereas for general $\Lambdataum$ it depends on $\Theta$ and must be retained.

\section{Observability Analysis}
\label{sec:observability}
A crucial aspect of any calibration method is the observability of its parameters.
Because the acting contact wrenches remain unknown, we must determine how much measurement data is required to fully calibrate the system.
In this experiment, $N$ joint configurations are sampled uniformly as $q^{(i)} \sim \mathcal{U}([-\pi, \pi]^n)$.
In the subsequent experiments, the applied wrench is either completely unknown or limited to a single measurement.

The observability of the calibration parameters of a measurement-function model $\measurementfunmodel$ can be evaluated by calculating the rank of the Fisher information matrix $\mathcal{I}$ defined as
\begin{equation}
    \mathcal{I} = \sum_{i=1}^{N} J_{\Theta}^{(i) T} \big(\Sigma_{\Deltataucov}^{(i)}\big)^{-1} J_{\Theta}^{(i)}
\end{equation}
with
$$
J_{\Theta}^{(i)} = \frac{\partial \invmeasfun}{\partial \Theta}\bigg\rvert_{\Theta=\Theta_0}
$$
being evaluated at the nominal parameters without measurement noise.
The assumed contact model as well as the certainty about the external measurement is directly affecting $\Sigma_{\Deltataucov}^{(i)}$.

The presented calibration method is applied to the \mbox{DLR Hand~II} \cite{Butterfass2001} in simulation.
To gain information from an intrinsic measurement, i.e. a measurement without a known external wrench, it must be ensured that $\legittorquespacei \subsetneq \mathbb{R}^n$.
To achieve this, two aspects are important:
1.) the number of degrees of freedom $n$ and
2.) the rank of $\Jcontact^T$ which can be adjusted by the contact model expressed by $\Bci$.

\begin{figure}
    \centering
    \includegraphics[width=0.8\linewidth]{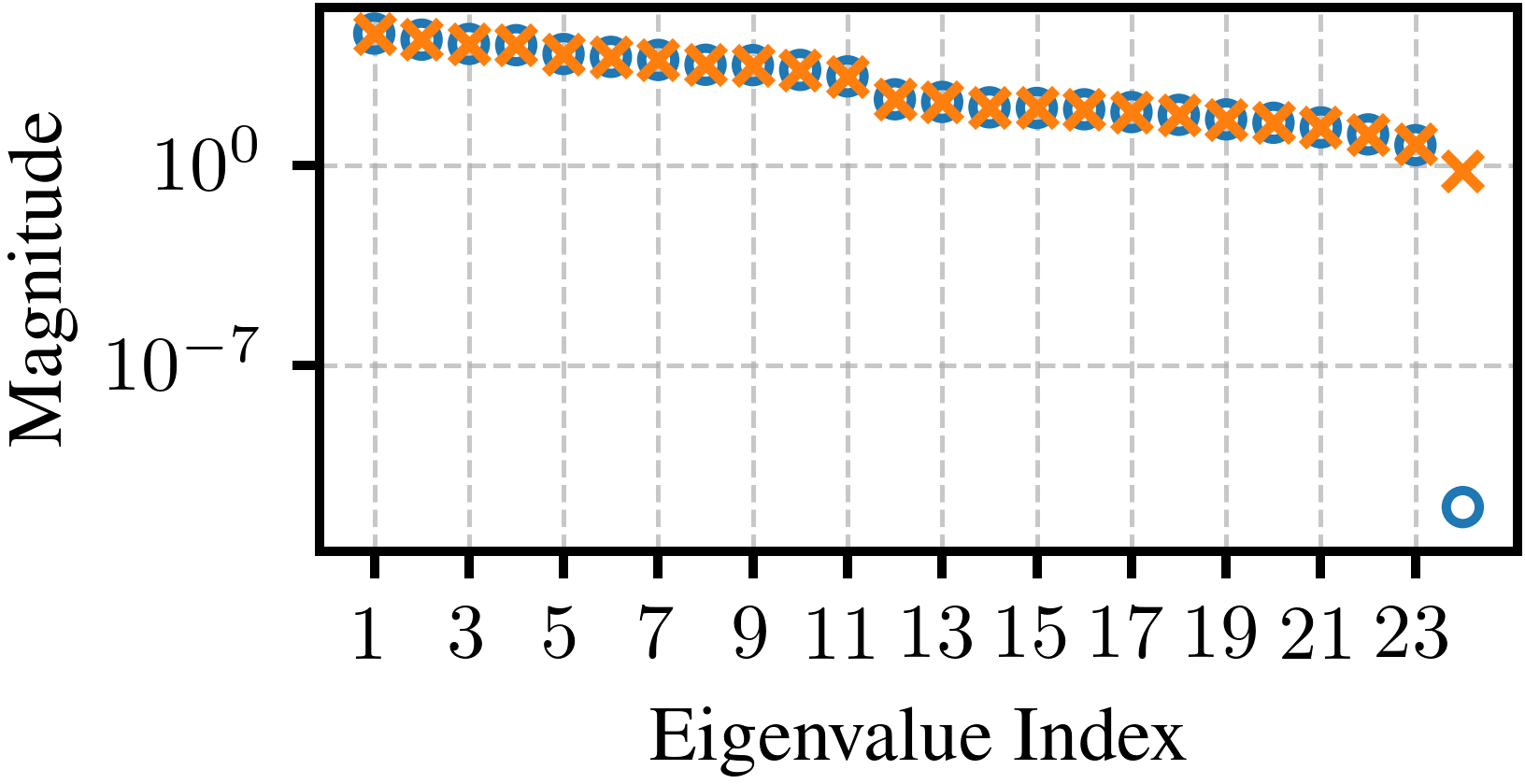}
    \caption{The eigenvalues of the DLR Hand~II Fisher information matrix for a setting with a linear gain and an offset for each of the twelve DOF without any external measurement (\textcolor{blue}{\pmb{$\circ$}}) and with a single external measurement (\textcolor{orange}{\pmb{$\times$}}).}
    \label{fig:hand_observability}
\end{figure}

As shown in \cref{fig:hand2}, each finger of the DLR Hand~II has three actuated degrees of freedom with an additional positional equality constraint between the third and the fourth joint.
Two fingers pushing against each other's tips therefore form a chain of six rotational degrees of freedom.
To model the contact between the two rubbery fingertips, it is well-reasoned to believe that arbitrary forces can be absorbed along all three translational dimensions, while torques are assumed to be counteracted only around the contact normal axis $z$ \cite{murray1994}, leading to $\rank(\Bci) = 4$ and therefore ensuring an information gain.
The results of the observability analysis are shown in \cref{fig:hand_observability}, where a linear gain and an offset for the torque is fitted for each of the twelve degrees of freedom.
It becomes clear that a single external measurement is sufficient to determine all parameters.
In the first case (\textcolor{blue}{\pmb{$\circ$}}), the eigenvector associated with the smallest eigenvalue is $\frac{1}{\sqrt{12}}[\mathbf{1}_{12}^T, \mathbf{0}_{12}^T]^T$, indicating that the linear gains are only identifiable up to a common scaling factor, while the offsets are fully determined.

\section{Experimental Validation}
The proposed calibration method is validated with experiments on the DLR Hand~II \cite{Butterfass2001}.

\subsection{Data Collection Procedure}
First, data must be collected from a real hand system.
\citet{Tenhumberg2023-Hand} evaluate methods for selecting joint configurations that maximize the information contained in each sample.
The gravitational terms are negligible.

For the two frictional fingertips in contact, rolling frictions are the only modes that cannot occur, resulting in a four-dimensional subspace of valid wrenches with $\rank(B_\text{c}) = 4$.
The complete procedure takes only around six minutes for 50 individual contacts.
Each contact recording consists of multiple steps:
\begin{enumerate}
    \item In advance, the contact poses between two fingers are generated.
    \item A collision-free trajectory from the initial pose to the contact pose is also planned offline, as described by \citet{Tenhumberg2023-Hand}.
    \item The trajectory is executed and the fingers move toward each other.
    \item As soon as a wrench or torque threshold is reached, a contact between the fingertips is assumed.
    \item The kinematic Jacobian at the contact point with respect to the joints is computed and used to drive along the contact normal with a Cartesian impedance controller. While direct wrench control would be smoother in this case for a well-calibrated system, impedance control is more robust for uncalibrated systems.
    \item Once a second threshold is reached, the finger trajectory is followed in reverse.
    \item After recording the data, contact samples can be extracted either at uniform temporal intervals (up to $\SI{1}{kHz}$) or at specific estimated wrench levels.
    \item If required, a single external measurement to determine the scaling using a force gauge is conducted while a single finger is pressing against it.
    This is not required if the torque measurements are only needed, for example, to balance exerted wrenches.
\end{enumerate}

\subsection{Performance and Results}

\begin{figure}[t]
    \centering
    \includegraphics[width=\linewidth]{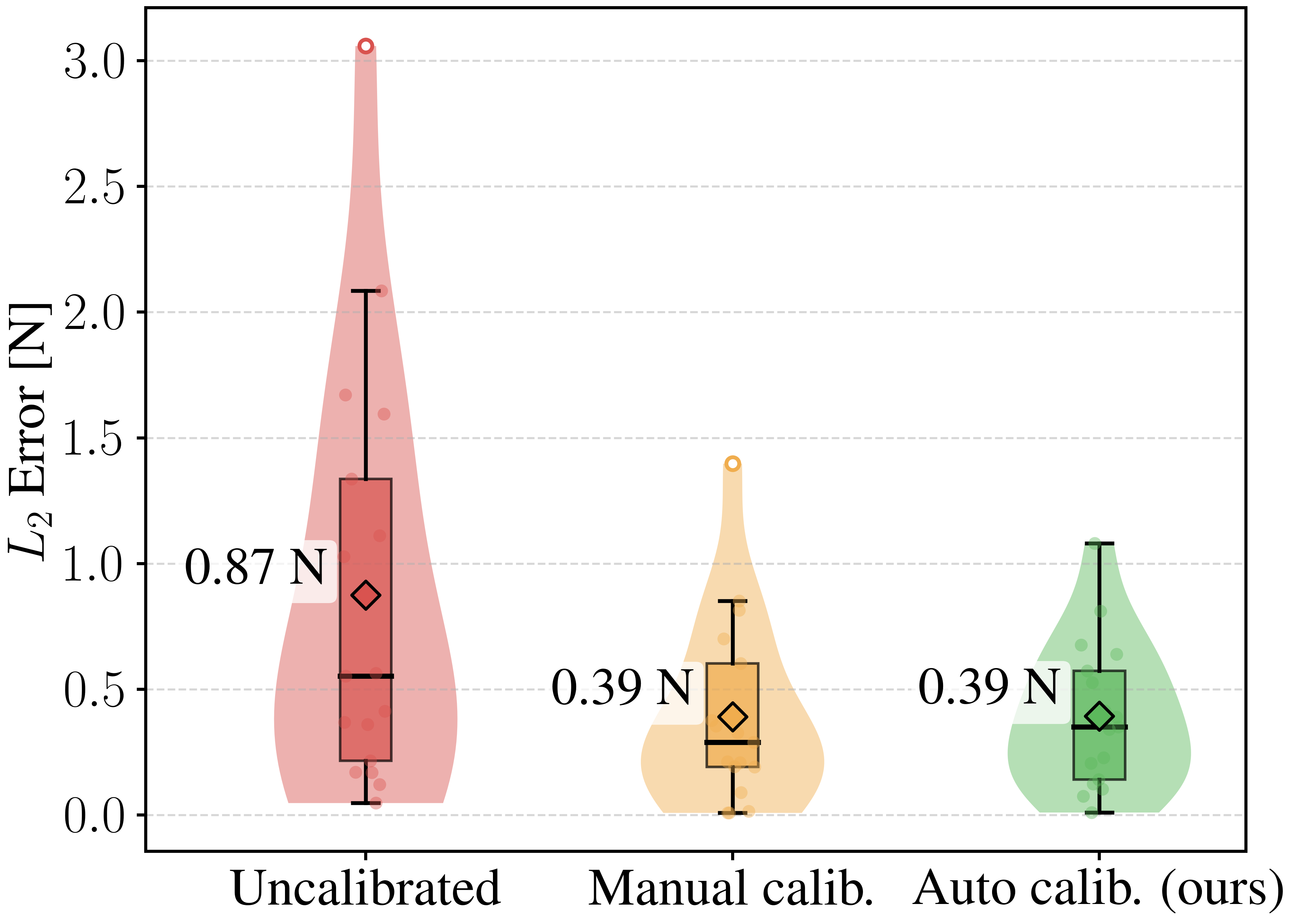}
    \caption{The results of the calibration procedure on a test set of 17 real external measurements.
    The automatic calibration (ours) uses the self-generated contact samples and only a single external measurement for metric scaling.
    The manual calibration denotes a set of parameters determined during and after the assembly of a single finger of the \mbox{DLR Hand II} using a mount and weights before it is installed in the hand.
    The numerical value of the mean is displayed alongside its marker.
    Note how the manual calibration still results in a test measurement ending up as an outlier.
    The box plot whiskers extend to the furthest data point within 1.5 times the interquartile range (IQR).}
    \label{fig:results}
\end{figure}

The results are shown in \cref{fig:results}.
The evaluation was conducted on a distinct dataset of 17 test measurements acquired via an external force sensor, involving all fingers, in different directions, and capturing varying magnitudes typical for manipulation tasks.
As calibration parameters, one linear gain per torque sensor is used.
In these hardware experiments, the torque offsets are not estimated jointly but determined beforehand by zeroing the torque measurements in a predefined pose without external contact.
Within the presented framework, this corresponds to samples with a known acting wrench of $\SI{0}{N}$, which determine the offsets independently of the gains.
Even though the offsets are observable by the presented procedure as shown in \cref{sec:observability}, zeroing is nonetheless preferred in practice, since offsets drift between power cycles and are re-zeroed at startup anyway, whereas gains remain stable over longer periods.
This reduces the number of parameters estimated from contact data and thereby the number of required contacts.
None of the test data was used in the calibration process.
Assuming baseline parameters averaged from a larger set of \mbox{DLR Hand II} fingers, the uncalibrated system yields a mean error of \SI{0.87}{N}.
Using only a single external measurement for metric scaling, our automated calibration procedure reduces this error by a factor of over $2.2$, achieving a final error of \SI{0.39}{N} in just six minutes.
Crucially, this rapid and automated approach delivers the same precision as the exhaustive, \mbox{per-finger} manual calibration.
These results were validated on a test set with torques ranging from \SI{0.29}{Nm} to \SI{0.86}{Nm} (yielding \SI{3}{N} to \SI{6}{N} at the fingertip), which reflects standard operating conditions.
Direct benchmarking against the related work in \cref{sec:intro} is infeasible because the finger's inertia tensor is extremely small compared to its motor capabilities, and no external masses can be mounted to the fingertips.
\subsection{Algorithmic Robustness}
\cref{tab:J_error} demonstrates the resilience of the proposed calibration method against artificially introduced, uniformly distributed joint angle offsets.
For each offset range, 10 sets of joint offsets are sampled.
The right column shows the mean (over drawn offsets tuples) of the mean (over the test measurements) of the wrench $L_2$ errors.
It is important to note that this evaluation is done using data collected on the real system, meaning that the very first row shows the precision actually achievable, which coincides with the accuracy of the tedious, manual disassembly and calibration process.
The data show that the mean $L_2$ error degrades gracefully as position inaccuracies increase.
Even under extreme simulated offsets of up to $\pm10.0^\circ$, the system maintains an error of $\SI{0.58}{N}$.
This still represents a substantial improvement over the uncalibrated error of $\SI{0.87}{N}$.
Crucially, the $\pm0.0^\circ$ row represents the actual performance achieved using the system's internal position sensors, confirming that this high level of torque sensor calibration is practically attainable in situ.
Furthermore, injecting simulated angular offsets confirms that the method's success relies on a robust algorithmic design rather than an idealized testbed.
\begin{table}
    \centering
    \caption{Analysis of the robustness of the method}
    \begin{tabular}{| l @{} S[table-format=-2.1] @{${}^\circ$, } S[table-format=2.1] @{${}^\circ$)} l | S[table-format=1.4] |}
        \hline
        \multicolumn{4}{|l|}{\textbf{Joint Sensor Offset Distribution}} & \multicolumn{1}{c|}{\textbf{Mean of Mean $L_2$ Error}} \\
        \hline
        \hline
        $\mathcal{U}($ & -0.0  & 0.0  & ~ (constant) & \SI{0.39}{N} \\
        \hline
        $\mathcal{U}($ & -2.5  & 2.5  &              & \SI{0.40}{N} \\
        \hline
        $\mathcal{U}($ & -5.0  & 5.0  &              & \SI{0.46}{N} \\
        \hline
        $\mathcal{U}($ & -7.5  & 7.5  &              & \SI{0.53}{N} \\
        \hline
        $\mathcal{U}($ & -10.0 & 10.0 &              & \SI{0.58}{N} \\
        \hline
        \hline
        \multicolumn{4}{|l|}{Uncalibrated}           & \SI{0.87}{N} \\
        \hline
    \end{tabular}
    \label{tab:J_error}
\end{table}

\subsection{Contact-Model Mismatch}
\label{sec:contact_mismatch}
The method relies on a properly chosen contact selection matrix $\Bci$, and the consequences of a mismatch differ depending on whether the assumed model admits too many or too few wrench components.
If the assumed model is too permissive, i.e., $\Bci$ admits wrench components that do not occur, all real torques still lie within $\legittorquespacei$.
The estimate remains valid and only the information per sample decreases, vanishing entirely once $\rank(\Jcontact^T) = n$.
If the model is too restrictive, real torques leave $\legittorquespacei$ and the residual is wrongly attributed to sensor errors, biasing the estimate.
This motivates choosing $\Bci$ as small as possible while covering all possibly occurring wrenches: components whose occurrence is uncertain should be admitted rather than excluded.

For the soft, rounded fingertips of the \mbox{DLR Hand~II}, the rolling resistance is small, justifying $\rank(\Bci) = 4$, which is consistent with the achieved accuracy on the independent test set.
Rigid fingertips can justify a frictional point contact with $\rank(\Bci) = 3$ and thus more information per sample, whereas large, soft contact patches transmitting rolling torques require a higher rank.

\section{Conclusions}
In this work, a novel automatic and self-contained method for calibrating the torque sensors in a completely assembled hand within minutes is introduced, requiring at most a single external measurement and eliminating the need for tedious hardware teardowns.
The core idea is to use self-consistency constraints on the joint-torques induced via low-dimensional contact wrenches.
Building on this, a thorough Bayesian formulation has been derived that accounts for sensor and contact-model uncertainty and natively incorporates optional external measurements.
Experimental validation on the \mbox{DLR Hand~II} demonstrated that the procedure reduces the torque-sensor error to an average error of $\SI{0.39}{N}$ at the fingertip.
The runtime of this automated approach is only six minutes using 50 self-generated contact samples.
Its quantitative performance is on par with the established manual benchmark calibration, but which only works for the disassembled hand.

Since the introduced probabilistic framework can also natively incorporate calibration of the position sensors, the next step is to jointly calibrate the position encoders of a robotic hand, as shown by \citet{Tenhumberg2023-Hand}, alongside the torque-sensor calibration process presented here.

\end{document}